\documentclass{article}

\usepackage{microtype}
\usepackage{graphicx}
\usepackage{subcaption}
\usepackage{booktabs} 

\usepackage{hyperref}

\usepackage[preprint]{icml2027}

\usepackage{amsmath}
\usepackage{amssymb}
\usepackage{mathtools}
\usepackage{amsthm}
\usepackage[table]{xcolor}

\usepackage[capitalize,noabbrev]{cleveref}

\theoremstyle{plain}

\theoremstyle{definition}

\theoremstyle{remark}

\usepackage[textsize=tiny]{todonotes}

\icmltitlerunning{Let Tokens Compete Across Frames: Event-Structured Visual Memory Compression for VLN}

\begin{document}

\twocolumn[
  \icmltitle{Let Tokens Compete Across Frames: Event-Structured Visual Memory Compression for VLN}



  \icmlsetsymbol{equal}{*}

  \begin{icmlauthorlist}
        \icmlauthor{Weitao An}{xdu}
        \icmlauthor{Guangtao Lv}{xdu}
        \icmlauthor{Chenghao Xu}{hhu}
        \icmlauthor{Xu Yang}{xdu}
        \icmlauthor{Cheng Deng}{xdu}
  \end{icmlauthorlist}

  \icmlaffiliation{xdu}{School of Electronic Engineering, Xidian University, Xi'an, China}
  \icmlaffiliation{hhu}{College of Information Science and Engineering, Hohai University, Changzhou, China}
  
  \icmlcorrespondingauthor{Cheng Deng}{chdeng.xd@gmail.com}
  
  \icmlkeywords{Machine Learning, ICML}





  \vskip 0.3in
]



\printAffiliationsAndNotice{}  

\begin{abstract}

In vision-language navigation (VLN) with vision-language-action (VLA) models, agents must continually make timely decisions under a limited context budget.  Existing efficient VLN systems often compress time through sparse frame selection, while visual-token pruning methods reduce within-frame content according to relevance or redundancy. This frame-then-token treatment can allocate capacity to repeated views, exclude transient evidence before token selection, and overlook the asymmetric roles of current perception and historical memory. To address these limitations, we propose \textbf{Event-Structured Visual Memory Compression}, a training-free framework with two components: \textbf{Novelty-Guided Event Anchoring} selects event anchor frames from the candidate history to capture key moments whose visual content is not already covered by the current observation and previously selected anchors, and \textbf{Anchor-Bounded Spatio-Temporal Compression} uses the ordered anchors to delimit intervals in which tokens from every anchor and intermediate frame compete for a shared budget. The method keeps the current observation intact and requires neither action-query attention nor additional vision-encoder passes. On R2R-CE val-unseen, our method improves StreamVLN's success rate by
\(2.72\) percentage points with \(62.2\%\) fewer visual tokens,
reducing profiled refresh FLOPs and refresh latency by \(64.1\%\)
and \(25.4\%\), respectively.

\end{abstract}

\section{Introduction}
\label{sec:introduction}

\begin{figure}[t]
    \centering
    \includegraphics[width=\columnwidth]{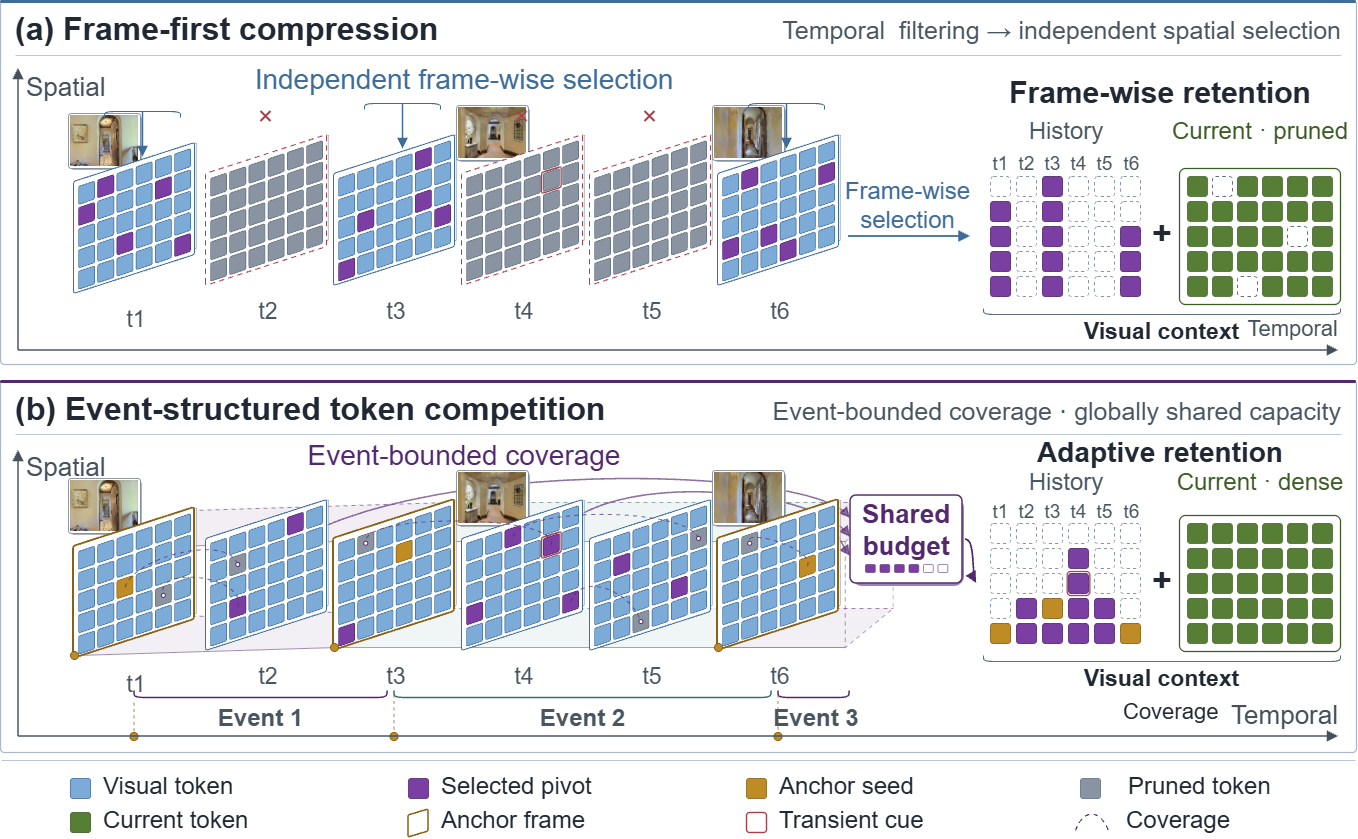}
    \caption{Motivation for event-structured visual memory compression.
    (a) Frame-first compression selects sparse historical frames before
    independent token pruning, potentially discarding intermediate cues
    and current-view details.
    (b) Our approach organizes history into anchor-bounded events and
    allows tokens from both anchors and intermediate frames to compete
    for a shared budget, while preserving the current view in full.}
    \label{fig:motivation}
\end{figure}

Vision-language navigation (VLN) requires an embodied agent to follow a natural-language instruction by repeatedly perceiving its surroundings and predicting navigation actions~\cite{anderson2018r2r,krantz2020r2rce}. Recent vision-language models and VLA-based VLN systems have substantially strengthened agents' instruction grounding and action reasoning in both simulated and real-world environments~\cite{zhou2024navgpt,zhang2024navid,zhou2024navgpt2,cheng2025navila}. Dense visual observations, however, impose a major computational burden: each observation produces many visual tokens, and retaining multiple observations increases visual-memory storage, decoder context length, and action latency~\cite{wei2025streamvln,lu2026stepnav}. Efficient visual-context modeling is therefore important for responsive VLN inference.

Existing methods reduce this cost along two complementary directions: compact temporal memory and visual-token compression. Sequential navigation models control the growth of history through hierarchical encoders, cached local context, or multi-rate visual memory, retaining only a limited representation of past observations for subsequent decisions~\cite{chen2021hamt,wei2025streamvln}. General multimodal compression methods instead rank, merge, or partition tokens using attention, salience, similarity, or diversity~\cite{shang2024prumerge,zhang2024sparsevlm,alvar2025divprune,zhang2025vispruner,wen2025dart,lee2026splitvlm}, while video-oriented methods additionally exploit redundancy across observations~\cite{ju2026forestprune}. Navigation-specific approaches further combine spatial and temporal reduction through task-specific fine-tuning or action-query guidance~\cite{lu2026stepnav,wang2026historyconditioned}. Collectively, these studies demonstrate that visual context is highly compressible, but they commonly determine which temporal observations to retain separately from which spatial tokens to preserve.

Despite this progress, such a frame-then-token decomposition can discard useful navigation evidence prematurely. Uniform sampling is insensitive to visual content, whereas keyframe-first pruning prevents tokens in non-selected frames from competing for the final budget, even when they capture a brief doorway, landmark, or turning point. Moreover, current perception and historical memory serve different roles: the current observation directly supports traversability and immediate action selection, while history primarily provides instruction progress and complementary memory. Our controlled analysis supports this asymmetry: replacing current-frame tokens causes substantially larger action-distribution changes than replacing the same number of selected historical tokens, while historical perturbation profiles contain multiple non-uniform peaks. These observations motivate preserving the current view densely and allocating historical capacity through token-level competition across time rather than hard frame-level elimination.

Motivated by this insight, we propose \textbf{Event-Structured Visual Memory Compression}, a training-free and plug-and-play framework that operates on projected, spatially pooled visual tokens without modifying the navigation model. \textbf{Novelty-Guided Event Anchoring} selects complementary historical moments according to what remains unexplained by the current observation and previously selected anchors, and uses them to organize recent history into temporal intervals. \textbf{Anchor-Bounded Spatio-Temporal Compression} then allows tokens from both anchor and intermediate frames to compete under an exact global history budget, while keeping the current observation intact. An incremental matrix-based implementation reuses visual features and pairwise coverage without requiring action-query attention or an additional encoder pass. 

Our main contributions are as follows:
\begin{itemize}
    \item We identify a current-history asymmetry in VLN and show that useful historical evidence is distributed across multiple non-uniform moments, motivating dense current perception and complementary historical memory.
    \item  We introduce Novelty-Guided Event Anchoring, which selects event anchor frames from candidate history to capture key moments whose visual content is not already covered by the current observation and previously selected anchors.
    \item We introduce Anchor-Bounded Spatio-Temporal Compression, which uses ordered anchors to delimit temporal events and allows tokens from all anchor and intermediate frames to compete for an exact global history budget without attention-based importance scores.
    \item We develop a training-free, plug-and-play solution for VLA-based VLN systems and demonstrate its performance-efficiency trade-off through navigation, question-answering, and cross-model transfer evaluations. 
\end{itemize}

\section{Related Work}
\label{sec:related_work}

\subsection{Vision-Language Navigation and Memory}

VLN grounds natural-language instructions in sequential egocentric
observations~\cite{anderson2018r2r,ku2020rxr,krantz2020r2rce}.
Earlier work improves generalization through data augmentation and
auxiliary objectives~\cite{fried2018speaker,tan2019envdrop},
and models history using recurrent states, hierarchical Transformers,
graphs, or maps~\cite{hao2020prevalent,hong2021vlnbert,chen2021hamt,chen2022duet,georgakis2022map}.
Recent approaches employ large vision-language models for reasoning
and action prediction~\cite{zhou2024navgpt,zhou2024navgpt2,zhang2024navid,cheng2025navila}.
StreamVLN combines rapidly updated current observations with periodically
refreshed history through SlowFast context modeling~\cite{wei2025streamvln}.
We study compression of this historical memory within the frozen policy.

\subsection{Efficient Visual Tokens in Multimodal Models}

Visual sequence length contributes directly to multimodal decoder
cost~\cite{li2023blip2,liu2024llava}.
Token-reduction methods use learned selection or adaptive
sampling~\cite{rao2021dynamicvit,liang2022evit,yin2022avit,fayyaz2022ats,xu2022evovit},
training-free merging~\cite{bolya2023tome}, decoder
attention~\cite{chen2024fastv}, or relevance and coverage
estimation~\cite{shang2024prumerge,yang2024visionzip,lee2026splitvlm}.
Among our evaluated baselines, SparseVLM applies text-guided decoder
sparsification~\cite{zhang2024sparsevlm}, DivPrune preserves feature
diversity~\cite{alvar2025divprune}, and VisPruner combines token
importance with redundancy reduction~\cite{zhang2025vispruner}.
Navigation additionally requires accounting for the distinct roles
of current perception and trajectory history.

\subsection{Spatio-Temporal Pruning for Navigation}

Efficiency methods exploit adaptive
computation~\cite{kang2025adaptivevln} and spatio-temporal redundancy.
STEP-Nav reduces spatial and temporal visual tokens for
LLM-based VLN~\cite{lu2026stepnav}, while A-MMR performs
history-conditioned pruning using action-related
evidence~\cite{wang2026historyconditioned}.
Our training-free method preserves the complete current view,
selects complementary anchors through cumulative novelty,
and lets anchor and intermediate-frame tokens compete for a global
history budget without action-query attention. This couples temporal
organization with spatial allocation while keeping the policy frozen.

\section{Method}
\label{sec:method}

\begin{figure*}[t]
    \centering
    \includegraphics[width=\textwidth]{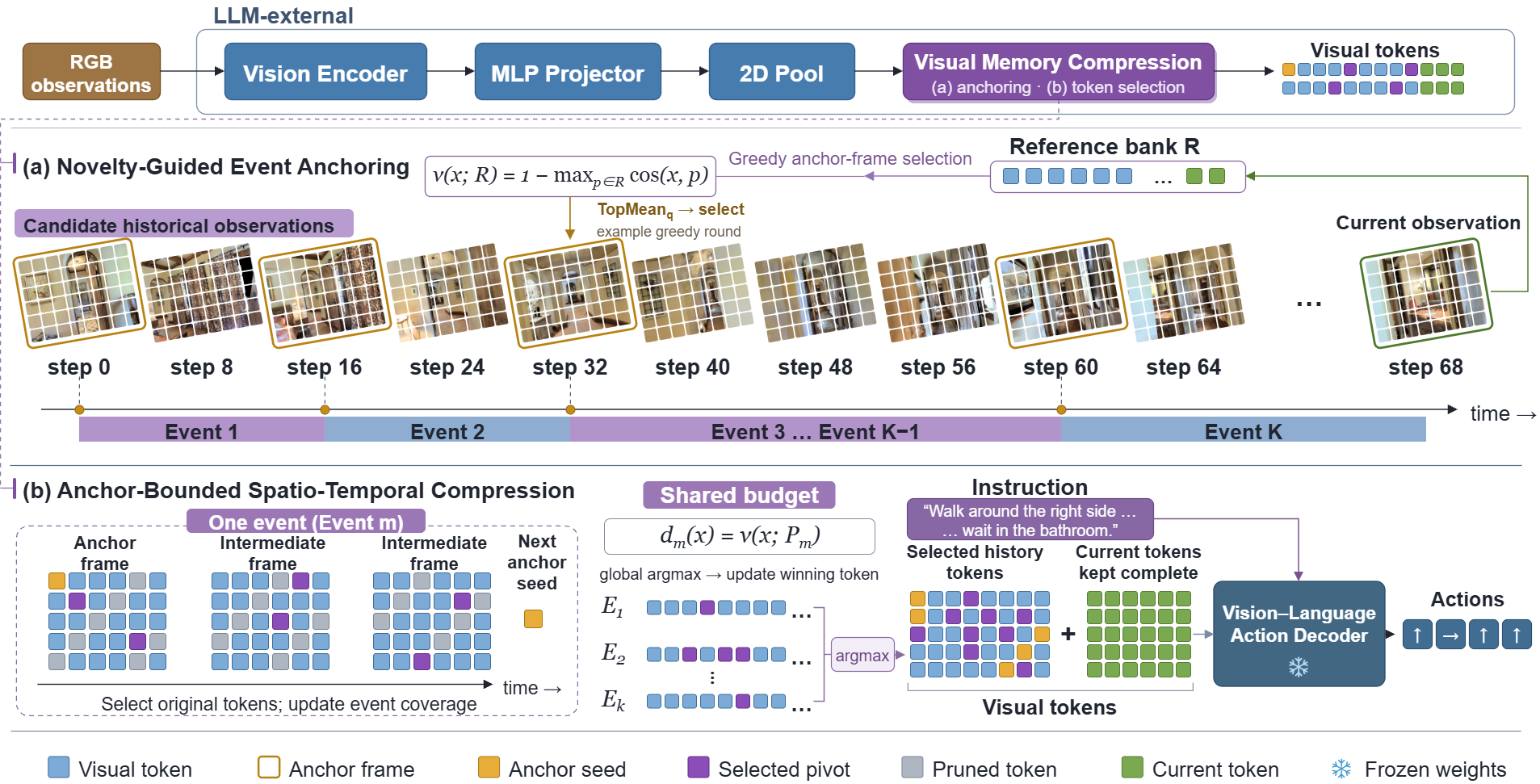}
    \caption{Overview of Event-Structured Visual Memory Compression.
    (a) Novelty-Guided Event Anchoring selects complementary historical
    frames relative to the current view and previously selected anchors,
    then orders them chronologically to delimit events.
    (b) Anchor-Bounded Spatio-Temporal Compression uses event-specific
    references and global token competition to allocate a shared
    historical budget across anchor and intermediate frames.
    The selected historical tokens and complete current view are supplied
    with the instruction to a frozen action decoder.}
    \label{fig:method}
\end{figure*}

We introduce \emph{Event-Structured Visual Memory Compression}
(\textbf{EVMC}), a training-free framework with two stages, as illustrated
in Figure~\ref{fig:method}. \emph{Novelty-Guided Event Anchoring}
organizes historical observations into intervals.
\emph{Anchor-Bounded Spatio-Temporal Compression} selects tokens through
event-specific redundancy estimation and global budget competition.
The current observation is preserved in full, and an incremental
implementation reuses frame-pair coverage and event-level similarities.

\subsection{Problem Formulation and Design Rationale}
\label{sec:method_overview}

The current observation supports immediate action, while history supplies
complementary evidence about the traversed route. We preserve dense current
perception and compress historical memory. To retain brief intermediate
cues and distinguish similar appearances at different stages, we let
historical tokens compete for a shared budget, with redundancy evaluated
using event-specific references.

At a memory-refresh step $t$, a frozen VLN policy receives a navigation instruction $\ell$, the current observation $o_t$, and a sequence of historical decision observations. For an observation at timestamp $\tau$, its existing visual front end produces:
\begin{equation}
    V_\tau=\operatorname{Pool}_{2\mathrm D}
    \bigl(g_\phi(f_\theta(o_\tau))\bigr)\in\mathbb R^{N\times d},
    \label{eq:visual_frontend}
\end{equation}
where $f_\theta$ is the vision encoder, $g_\phi$ is the visual projector, and $N$ and $d$ denote the number and dimension of pooled visual tokens. Their parameters $\theta$ and $\phi$ remain fixed. We write current tokens as $C=V_t$ and the $M$ candidate historical frames, ordered from oldest to newest, as $\mathcal H=(H_1,\ldots,H_M)$, with $H_i=\{h_{i,j}\}_{j=1}^{N}$ and $j$ indexing a spatial token.

Given a historical budget $B$, the compressor selects exactly $B$ original tokens from $\bigcup_{i=1}^{M}H_i$. The selected tokens are restored to frame-time and within-frame spatial order and combined with the complete current observation. The frozen action decoder receives $B+N$ visual tokens together with the instruction.

\subsection{Novelty-Guided Event Anchoring}
\label{sec:event_anchoring}

Both stages use residual novelty relative to a nonempty reference collection $R$:
\begin{equation}
    \nu(x;R)=1-\max_{p\in R}\cos(x,p),
    \label{eq:residual_novelty}
\end{equation}
where \(x\) is a candidate token, \(p\) a reference token, and \(\cos\) denotes cosine similarity. A higher novelty score indicates that \(x\) encodes local scene information that is visually distinct from that captured by the reference tokens in \(R\). Such tokens can therefore supplement the reference context with additional local scene details. Similarities use normalized features \(\hat{x}=x/\lVert x\rVert_2\).

Let $K_{\max}$ be the requested anchor count and $K=\min\{K_{\max},M,B\}$ the effective count. Initialize the reference collection with the current view, $R_0=C$, so anchor discovery is conditioned on evidence already available in full. At round $k\in\{1,\ldots,K\}$, score each unselected historical frame by:
\begin{equation}
    F(H_i;R_{k-1})=\operatorname{TopMean}_{q}
    \bigl(\{\nu(h_{i,j};R_{k-1})\}_{j=1}^{N}\bigr),
    \label{eq:frame_novelty}
\end{equation}
where $q\in(0,1]$ is the aggregation fraction and $\operatorname{TopMean}_{q}$ averages the largest $\lceil qN\rceil$ values. This aggregation highlights views containing local scene details that complement the current observation and selected anchors. The parameter $q$ controls how much of the spatial novelty distribution contributes to the frame score. The next anchor and reference collection are:
\begin{equation}
    \begin{aligned}
        i_k&\in\operatorname*{arg\,max}_{i\in\mathcal U_{k-1}}
        F(H_i;R_{k-1}),\\
        R_k&=R_{k-1}\cup H_{i_k},
    \end{aligned}
    \label{eq:anchor_selection}
\end{equation}
where $i_k$ is the selected frame index and $\mathcal U_{k-1}=\{1,\ldots,M\}\setminus\{i_1,\ldots,i_{k-1}\}$ contains the remaining indices. Each new anchor contributes all its tokens to the reference collection, adding its scene details to the comparison context. Candidates depicting similar visual content then receive lower priority, so subsequent anchors favor complementary views along the trajectory.

The greedy selection order reflects novelty. To recover temporal structure, sort the selected indices chronologically as $a_1<\cdots<a_K$. Event $m\in\{1,\ldots,K\}$ contains the token pool $E_m=\bigcup_{i=b_m}^{b_{m+1}-1}H_i$, with boundaries $b_1=1$, $b_m=a_m$ for $2\leq m\leq K$, and $b_{K+1}=M+1$. The first interval includes the prefix preceding $a_1$, giving a complete partition of the candidate history. These visually induced intervals define the candidate pools for the second stage. Each event contains its anchor $H_{a_m}$ and adjacent intermediate frames, whose tokens remain eligible for selection.

\subsection{Anchor-Bounded Spatio-Temporal Compression}
\label{sec:token_competition}

Let $B_{\mathrm{ref}}$ denote the host policy's uncompressed historical token count and $\rho_{\mathrm{hist}}\in[0,1)$ the historical pruning ratio. The output budget is:
\begin{equation}
    B=\min\!\left\{
    \left\lfloor(1-\rho_{\mathrm{hist}})B_{\mathrm{ref}}\right\rfloor,MN
    \right\}.
    \label{eq:history_budget}
\end{equation}
The pruning ratio is defined relative to the reference memory, while $M$ determines the candidate history. For $B=0$, the policy uses only $C$.

Each event is initialized with one token from its anchor. Let $\mu_m$ be the mean of the anchor's normalized features and $s_m$ the original token most aligned with it:
\begin{equation}
    \begin{aligned}
        \mu_m&=\frac{1}{N}\sum_{j=1}^{N}\hat h_{a_m,j},\\
        s_m&\in\operatorname*{arg\,max}_{h\in H_{a_m}}
        \hat h^{\top}\mu_m.
    \end{aligned}
    \label{eq:anchor_seed}
\end{equation}
Initialize the event's retained set as $S_m=\{s_m\}$. For $m<K$, use the reference collection $P_m=S_m\cup\{s_{m+1}\}$, incorporating the next event's seed as a fixed right-boundary reference. The final event uses $P_K=S_K\cup C$. These right-boundary references remain fixed during allocation. Each historical seed is retained and counted once through its own $S_m$, so the $K$ seeds consume $K$ historical positions. The remaining anchor and intermediate-frame tokens compete for the other $B-K$ positions.

The tokens in $P_m$ serve as reference tokens (pivots) for the event. Score an unselected token $x$ by:
\begin{equation}
    d_m(x)=\nu(x;P_m),\qquad x\in E_m\setminus S_m,
    \label{eq:event_novelty}
\end{equation}
where $d_m$ ranks candidates by the complementarity of their local scene content to the event's reference context. Higher-scoring tokens are prioritized to supplement this context with additional scene details, such as a doorway briefly observed along a corridor. Each event's scores depend on its retained tokens and fixed boundary references. Global competition selects:
\begin{equation}
    (m^\star,x^\star)\in
    \operatorname*{arg\,max}_{\substack{1\leq m\leq K\\x\in E_m\setminus S_m}}
    d_m(x).
    \label{eq:global_competition}
\end{equation}
The winning token $x^\star$ is added to $S_{m^\star}$ and its reference collection $P_{m^\star}$. Its scene content becomes part of the retained context for that event. Updating novelty reduces the priority of candidates depicting similar content and directs later selections toward complementary details. Scores in other events remain unchanged.

After $B-K$ selections, the retained sets satisfy $\sum_m|S_m|=B$. Beyond the seeds, the allocation to each event and frame emerges from competition. An intermediate frame can contribute several complementary tokens, while a repetitive frame can contribute none. Temporal organization and spatial selection are therefore coupled through the evolving event representations and one shared budget.

\subsection{Efficient Incremental Realization}
\label{sec:efficient_integration}

\paragraph{Frame-pair coverage reuse.}
Let $H_0=C$. For candidate frame $H_i$ and reference frame $H_g$,
define $u_{i,g}\in\mathbb R^N$ to store each candidate token's
maximum similarity to $H_g$. The vector $c_i^{(k)}\in\mathbb R^N$
stores each candidate token's maximum similarity across the current
view and the $k$ anchor frames:

\begin{equation}
    \begin{aligned}
        [u_{i,g}]_j
        &=\max_{1\leq r\leq N}
        \hat h_{i,j}^{\top}\hat h_{g,r},\\
        c_i^{(0)}&=u_{i,0},\\
        c_i^{(k)}
        &=\max\!\left\{c_i^{(k-1)},u_{i,i_k}\right\}.
    \end{aligned}
    \label{eq:incremental_coverage}
\end{equation}
Here, $j$ and $r$ index candidate and reference tokens, respectively,
and $i_k$ is the anchor selected at round $k$.
Vector maxima are elementwise throughout.
Frame scores apply $\operatorname{TopMean}_q$ to the residual novelty
$\mathbf 1-c_i^{(k-1)}$.
Frame-pair coverage vectors are computed on demand and cached
across overlapping windows, retaining $N$ values per ordered pair.
Cumulative coverage is initialized from the current view
at each refresh.

\paragraph{Matrix-based token competition.}
Let $Z_m\in\mathbb R^{n_m\times d}$ stack the normalized features
of event $m$, where $n_m=|E_m|$, and let $P_m^{(0)}$ contain
its seed and fixed right-boundary references.
Compute the event similarity matrix once per refresh and update
coverage as follows:
\begin{equation}
    \begin{aligned}
        G_m&=Z_mZ_m^{\top},\qquad
        \gamma_m^{(0)}
        =\max_{p\in P_m^{(0)}}Z_m\hat p,\\
        \gamma_m^{+}
        &=\max\!\left\{\gamma_m,G_m[:,r^\star]\right\}.
    \end{aligned}
    \label{eq:event_matrix_update}
\end{equation}
Here, $\gamma_m$ and $\gamma_m^{+}$ denote coverage before and
after selection, and $r^\star$ indexes the selected token in $Z_m$.
Candidate novelty is $\mathbf 1-\gamma_m$.
Each selection uses the corresponding column of $G_m$ and updates
only the winning event's coverage and highest unselected score.
Comparing the $K$ cached event maxima implements the global
selection rule in Eq.~\eqref{eq:global_competition}.

Cold-cache anchoring costs $O(KMN^2d)$ in similarity computation.
Building event matrices requires $O(d\sum_m n_m^2)$ time and
$O(\sum_m n_m^2)$ additional storage.
Subsequent allocation costs
$O(\sum_m(|S_m|-1)n_m+(B-K)K)$,
where $|S_m|$ is the final retained count, including the seed.
Reusing these similarities avoids repeated feature comparisons,
making iterative allocation independent of the feature dimension $d$.

\paragraph{Online inference.}
Visual features are computed once, and compressed history is reused
until the next refresh while current observations remain dense.
The selected history $S=\bigcup_m S_m$, restored to source order,
is combined with the complete current view:
\begin{equation}
    \widetilde V_t=[S;C],\qquad
    |S|=B,\quad |\widetilde V_t|=B+N,
    \label{eq:compressed_context}
\end{equation}
where the semicolon denotes concatenation.
The frozen policy receives $\widetilde V_t$ and instruction $\ell$,
using original token embeddings throughout.

\section{Experiments}
\label{sec:experiments}

\subsection{Experimental Setup}
\label{sec:experimental_setup}

\paragraph{Benchmarks and metrics.}
We evaluate on the R2R-CE val-unseen split
(\(1{,}839\) episodes)~\cite{krantz2020r2rce}, the complete RxR-CE
val-unseen split (\(3{,}669\) episodes)~\cite{ku2020rxr}, and a ScanQA validation set with \(4{,}675\) questions from \(71\)
scenes~\cite{azuma2022scanqa}. Navigation metrics are success rate (SR),
success weighted by path length (SPL), oracle success (OS), navigation
error (NE), and normalized dynamic time warping (nDTW).
The success radius is \(3\) m. ScanQA uses BLEU-1/4, ROUGE-L, METEOR,
CIDEr, and exact match (EM). Navigation scores are reported in percent,
except NE in meters.

\paragraph{Models and protocol.}
Unless otherwise stated, experiments use the frozen StreamVLN v1.3
checkpoint~\cite{wei2025streamvln}; model transfer uses frozen NaVILA.
At a memory refresh, StreamVLN uniformly samples eight frames from the
available episode history, yielding \(1{,}568\) historical tokens and
\(196\) current tokens. Our default selects eight anchors from the latest
sixteen historical decision frames with \(q=0.4\), retains \(470\) historical tokens,
and preserves the complete current frame. We compare against adaptations of
A-MMR~\cite{wang2026historyconditioned},
SparseVLM~\cite{zhang2024sparsevlm},
DivPrune~\cite{alvar2025divprune}, and
VisPruner~\cite{zhang2025vispruner}. These methods retain StreamVLN's
all-history Uniform-8 sampler and their method-specific selection rules
and insertion points. Visual-token budgets are matched to \(666\) or
\(823\), measured at decoder input for external pruners and after the final
pruning stage for SparseVLM. A-MMR is reimplemented from its
paper; no model parameters are updated.

\begin{table*}[ht]
\centering
\caption{
Full R2R-CE val-unseen results on an NVIDIA RTX PRO 6000 GPU.
Methods are compared at matched retained visual-token budgets,
while preserving their native pruning locations.
Pruning ratios in the group headers refer to our historical-token
compression. 
Although the original StreamVLN paper describes a ``voxel pruning''
technique, at the time of our experiments, its implementation details
and code were not publicly available. Consequently, our results
exclude voxel pruning to ensure fair comparison.
A-MMR is our best-effort reproduction following the original paper,
with results broadly consistent with those reported by its authors.
}
\label{tab:r2r_main}

\begin{tabular*}{\textwidth}{
    @{\extracolsep{\fill}}lrrrr@{}
}
\toprule
& \multicolumn{4}{c}{R2R-CE val-unseen} \\
\cmidrule(lr){2-5}
Method
& SR (\%) $\uparrow$
& SPL (\%) $\uparrow$
& OS (\%) $\uparrow$
& NE (m) $\downarrow$ \\
\midrule

\rowcolor[gray]{0.90}
\multicolumn{5}{c}{
    \textbf{\textit{Retained visual tokens: 1,764
    (unpruned reference)}}
} \\
StreamVLN (Unpruned)
& 56.61 & 50.35 & 64.38 & 4.85 \\
\midrule

\rowcolor[gray]{0.90}
\multicolumn{5}{c}{
    \textbf{\textit{Retained visual tokens: 823
    (ours: 60\% history pruning)}}
} \\
SparseVLM
& 45.57 & 40.69 & 52.15 & 5.71 \\
DivPrune
& 48.29 & 38.73 & 63.68 & 5.43 \\
VisPruner
& 50.08 & 39.20 & 64.06 & 5.52 \\
A-MMR
& 53.24 & 43.55 & 66.56 & 5.00 \\
\textbf{Ours}
& \textbf{59.38} & \textbf{51.99}
& \textbf{68.57} & \textbf{4.68} \\
\midrule

\rowcolor[gray]{0.90}
\multicolumn{5}{c}{
    \textbf{\textit{Retained visual tokens: 666
    (ours: 70\% history pruning)}}
} \\
SparseVLM
& 42.96 & 38.42 & 49.70 & 5.97 \\
DivPrune
& 42.31 & 30.44 & 69.33 & 6.22 \\
VisPruner
& 42.69 & 31.01 & 69.22 & 6.06 \\
A-MMR
& 48.56 & 37.16 & 71.23 & 5.62 \\
\textbf{Ours}
& \textbf{59.33} & \textbf{50.42}
& \textbf{71.40} & \textbf{4.83} \\

\midrule

\rowcolor[gray]{0.90}
\multicolumn{5}{c}{
    \textbf{\textit{Retained visual tokens: 509
    (ours: 80\% history pruning)}}
} \\
Ours
& 52.58 & 41.76 & 77.05 & 5.67 \\

\bottomrule
\end{tabular*}
\end{table*}

\subsection{Main Results and Efficiency}
\label{sec:r2r_main}

Table~\ref{tab:r2r_main} reports the comparison.
At the matched \(666\)-token budget, our method gives the highest SR,
SPL, and OS and the lowest NE among the pruning methods.
Compared with A-MMR, it improves SR and SPL by \(10.77\) and
\(13.26\) percentage points, respectively, and achieves higher OS
(\(71.40\%\) versus \(71.23\%\)). Relative to uncompressed
StreamVLN, our method removes \(62.2\%\) of the visual context and
improves SR and SPL by \(2.72\) and \(0.07\) percentage points, respectively.
The \(60\%\) setting attains \(59.38\%\) SR and \(51.99\%\) SPL
with \(823\) visual tokens, improving over StreamVLN by
\(2.77\) and \(1.64\) percentage points.

\begin{table*}[t]
\centering
\small
\caption{
Efficiency recorded on the complete R2R-CE val-unseen split.
Latencies are reported in milliseconds; Refresh TF denotes the
profiler-supported lower-bound FLOP count per refresh decision.
Model latency covers the timed generation call, including visual
encoding, any in-call compression, and action decoding.
Action FPS uses executed environment steps divided by cumulative
model time; E2E FPS uses total recorded episode time.
}
\label{tab:r2r_efficiency}
\resizebox{\textwidth}{!}{%
\begin{tabular}{lrrrrrrr}
\toprule
Method
& Tokens \(\downarrow\)
& Comp. (ms) \(\downarrow\)
& Refresh lat. (ms) \(\downarrow\)
& Model lat. (ms) \(\downarrow\)
& Action FPS \(\uparrow\)
& E2E FPS \(\uparrow\)
& Refresh TF \(\downarrow\) \\
\midrule
\rowcolor[gray]{0.90}
StreamVLN
& 1,764 & 0.00 & 397.75 & 285.37 & 13.81 & 3.94 & 32.78 \\
\midrule
SparseVLM
& 666 & 71.71 & 373.33 & 278.81 & 13.95 & 3.99 & 23.21 \\
DivPrune
& 666 & \textbf{10.94} & 360.93 & \textbf{252.86} & 15.75 & 3.96 & 17.56 \\
VisPruner
& 666 & 39.11 & 517.48 & 310.54 & 12.82 & 3.55 & 17.12 \\
A-MMR
& 666 & 22.12 & 435.90 & 293.25 & 13.55 & 3.70 & 17.13 \\
\textbf{Ours}
& 666 & 13.81 & \textbf{296.62} & 271.52
& \textbf{14.55} & \textbf{4.10} & \textbf{11.77} \\
\midrule
\(\Delta\) vs. StreamVLN (\%)
& \(-62.2\) & -- & \(-25.4\) & \(-4.9\)
& \(+5.4\) & \(+3.9\) & \(-64.1\) \\
\bottomrule
\end{tabular}
}
\end{table*}

Table~\ref{tab:r2r_efficiency} separates refresh computation from runtime.
Our profiled refresh cost is \(11.77\) TF, compared with \(32.78\) TF for
StreamVLN, a \(64.1\%\) reduction; the competing pruners range from
\(17.12\) to \(23.21\) TF. Against the
exclusively measured StreamVLN reference, refresh latency decreases from
\(397.75\) to \(296.62\) ms and mean model latency from \(285.37\) to
\(271.52\) ms. Action FPS increases from \(13.81\) to \(14.55\), while
end-to-end FPS increases from \(3.94\) to \(4.10\).

\subsection{Ablation Studies}
\label{sec:ablations}

\paragraph{Anchoring and token competition.}
Table~\ref{tab:component_ablation} separates temporal anchoring from
spatio-temporal token competition. At the displayed values, Full exceeds
Uniform by \(3.32\) SR points and \(1.51\) SPL points, and exceeds
Anchor-only by \(6.31\) and \(4.76\) points, respectively. Its NE is also
lower than both compressed ablations. This ordering is consistent with
using anchors to organize competition while retaining intermediate frames
as token candidates.

\begin{table}[t]
\centering
\footnotesize
\caption{
Module ablation on R2R-CE val-unseen
(SR/SPL/OS: \%; NE: m).
Anchoring specifies uniform or novelty-guided anchor selection.
Anchor pools contain only selected anchor frames; Event pools
additionally include intermediate frames.
All compressed variants use global token competition with adaptive
allocation and retain \(470+196=666\) visual tokens.
}
\label{tab:component_ablation}
\resizebox{\columnwidth}{!}{%
\begin{tabular}{lllrrrr}
\toprule
\multicolumn{3}{c}{Configurations}
& \multicolumn{4}{c}{Evaluation scores} \\
\cmidrule(lr){1-3}\cmidrule(lr){4-7}
Variant
& Anchoring
& Pool
& SR \(\uparrow\)
& SPL \(\uparrow\)
& OS \(\uparrow\)
& NE \(\downarrow\) \\
\midrule
Baseline
& Uniform & -
& 56.61 & 50.35 & 64.38 & 4.85 \\
Uniform
& Uniform & Event
& 56.01 & 48.91 & 65.04 & 5.27 \\
Anchor-only
& Novelty & Anchor
& 53.02 & 45.66 & 68.79 & 5.38 \\
\textbf{Full}
& Novelty & Event
& \textbf{59.33} & \textbf{50.42} & \textbf{71.40} & \textbf{4.83} \\
\bottomrule
\end{tabular}%
}
\end{table}

\begin{figure}[t]
    \centering
    \includegraphics[width=\columnwidth]{\detokenize{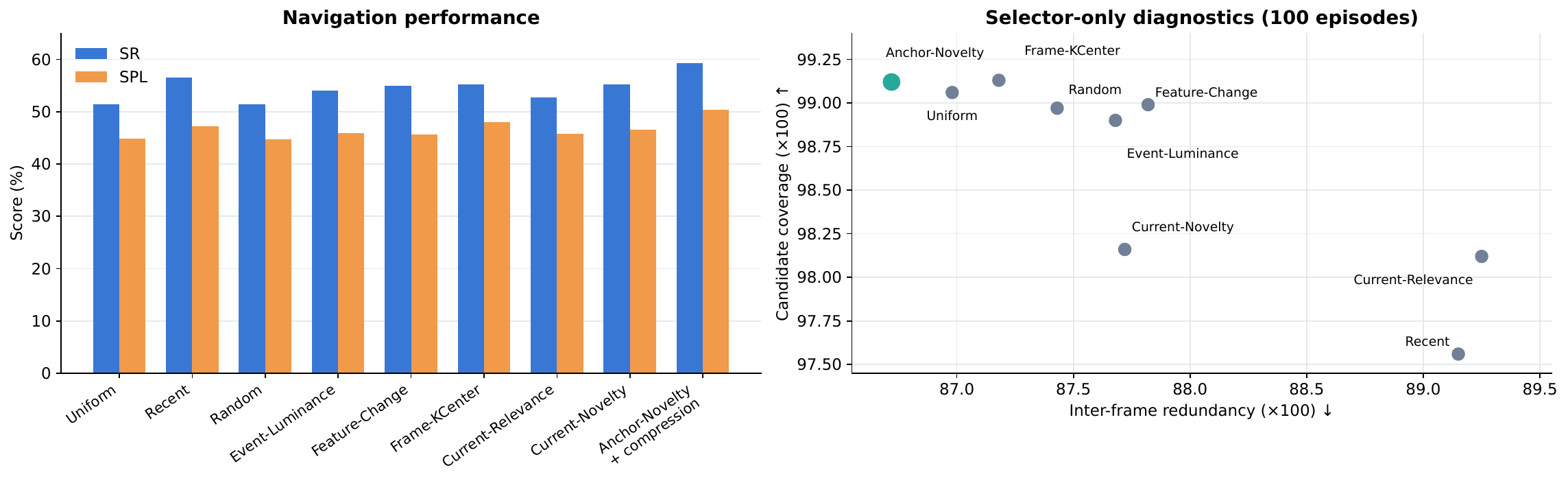}}
    \caption{Temporal frame-selection comparison. Each method selects
    eight complete historical frames from the latest sixteen historical
    decision observations, without token compression. Left: SR and SPL. Right: inter-frame redundancy
    and candidate coverage, shown as cosine similarity
    multiplied by 100. Using mean-pooled token embeddings as frame features,
    redundancy is the mean pairwise similarity within the selected set;
    coverage is the mean maximum similarity from each candidate frame to
    the selected set.}
    \label{fig:frame_selection_main}
\end{figure}

\paragraph{Alternative temporal anchors.}
Figure~\ref{fig:frame_selection_main} compares temporal selectors
on \(1{,}839\) R2R-CE val-unseen episodes. Each selector selects eight historical frames from the latest sixteen candidates.
Anchor-Novelty achieves the highest SR of \(59.33\%\), with the
lowest inter-frame redundancy (\(86.72\%\)) and coverage close to
Frame-KCenter (\(99.12\%\) versus \(99.13\%\)).
These results support selecting complementary historical views
that reduce visual repetition while maintaining broad candidate
coverage.

\begin{figure}[t]
    \centering
    \includegraphics[width=\columnwidth]{\detokenize{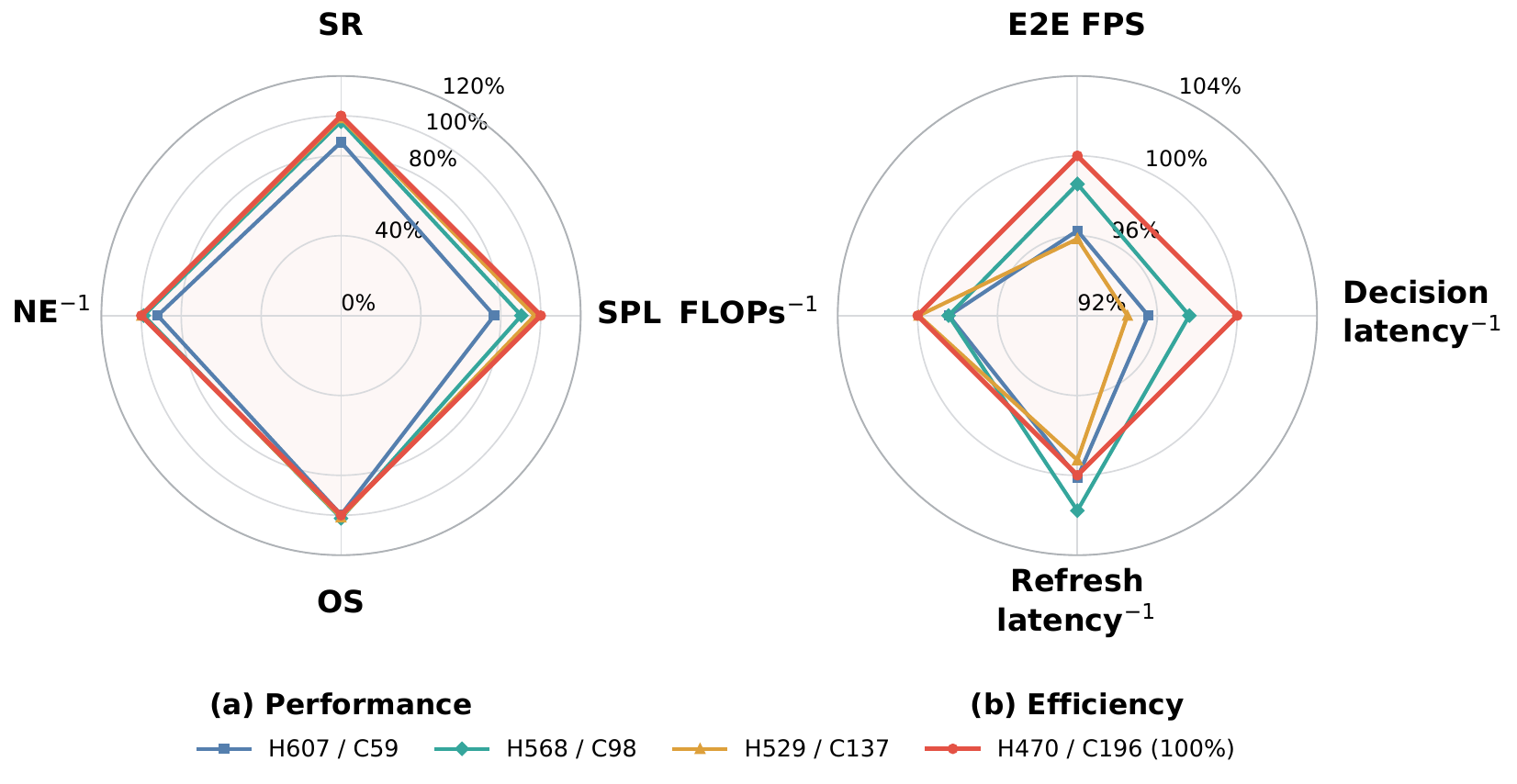}}
    \caption{Fixed-total-budget allocation: (a) navigation performance
    and (b) efficiency. H and C denote historical and current visual
    tokens, respectively; every configuration retains \(666\) tokens.
    Scores are normalized to H470/C196 (\(100\%\)).}
    \label{fig:budget_allocation_main}
\end{figure}

\paragraph{Memory budget and current-view allocation.}
Figure~\ref{fig:budget_allocation_main} examines the allocation of a
fixed \(666\)-token budget between current perception and history.
H470/C196 achieves the highest SR and SPL, while progressively
reducing the current-view budget degrades path efficiency.
It also provides the highest end-to-end FPS and the lowest decision
latency, whereas H568/C98 achieves the lowest refresh latency.
These results favor preserving dense current perception over
reallocating its tokens to historical memory.
We therefore adopt H470/C196 as the default, retaining all \(196\)
current-view tokens and compressing only history.

\begin{figure}[t]
    \centering
    \includegraphics[width=\columnwidth]{\detokenize{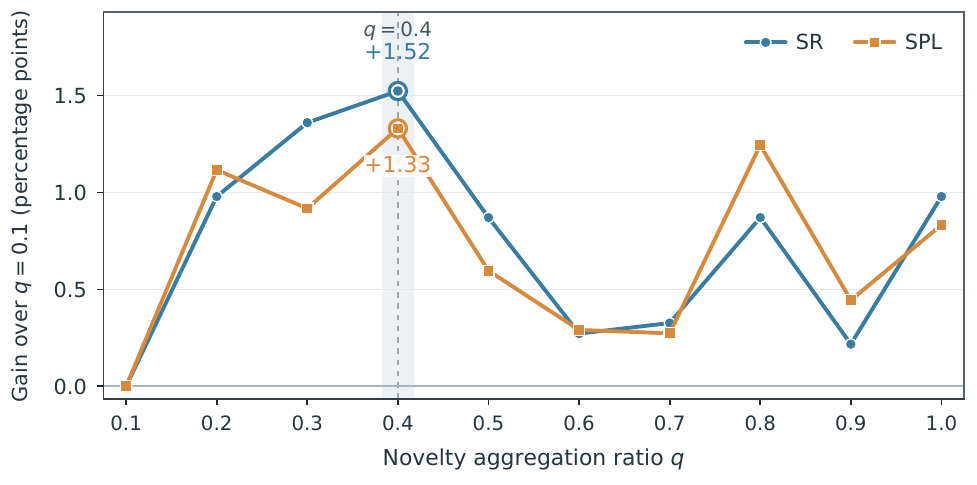}}
    \caption{Measured Top-\(q\) ablation on R2R-CE val-unseen.}
    \label{fig:topq_measured_main}
\end{figure}

\paragraph{Top-\(q\) novelty aggregation.}
Figure~\ref{fig:topq_measured_main} SR and SPL gains relative
to \(q=0.1\) across ten aggregation ratios, each evaluated on all
\(1{,}839\) R2R-CE val-unseen episodes. MeanTop-40\% achieves the
largest gains of \(1.52\) and \(1.33\) percentage points in SR and
SPL, respectively, corresponding to \(59.33\%\) SR and \(50.42\%\)
SPL. Averaging all token novelties (\(q=1.0\)) yields smaller gains
of \(0.98\) and \(0.83\) percentage points. Performance varies
non-monotonically with \(q\), and we adopt \(q=0.4\) as the default
for anchor scoring.

\subsection{Mechanistic Analysis}
\label{sec:mechanistic_analysis}

\paragraph{Pruning scope.}
Table~\ref{tab:current_protection} reapplies each competing selector while
protecting the complete current frame and assigning the \(470\)-token budget
only to history. At the same total budget, SR increases by
\(7.07\)-\(13.76\) points and SPL by \(7.37\)-\(16.84\) points.
This benefit is consistent across all four selectors, supporting an
asymmetric allocation between current perception and historical memory.

\begin{table}[t]
\centering
\small
\setlength{\tabcolsep}{2pt}
\caption{
Effect of pruning scope at a matched \(666\)-token budget
(SR/SPL: \%; gains: percentage points).
\textit{All-visual} applies each method's native pruning scope;
\textit{History-only} retains all \(196\) current tokens and prunes history to \(470\).
}
\label{tab:current_protection}
\begin{tabular*}{\columnwidth}{
    @{\extracolsep{\fill}}lrrrrrr@{}
}
\toprule
& \multicolumn{2}{c}{All-visual}
& \multicolumn{2}{c}{History-only}
& \multicolumn{2}{c}{Gain} \\
\cmidrule(lr){2-3}
\cmidrule(lr){4-5}
\cmidrule(lr){6-7}
Method
& SR \(\uparrow\)
& SPL \(\uparrow\)
& SR \(\uparrow\)
& SPL \(\uparrow\)
& \(\Delta\)SR
& \(\Delta\)SPL \\
\midrule
SparseVLM
& 42.96 & 38.42 & 50.79 & 45.79 & +7.83 & +7.37 \\
DivPrune
& 42.31 & 30.44 & 54.32 & 44.91 & +12.02 & +14.47 \\
VisPruner
& 42.69 & 31.01 & 56.44 & 47.84 & +13.76 & +16.84 \\
A-MMR
& 48.56 & 37.16 & 55.63 & 46.74 & +7.07 & +9.58 \\
\bottomrule
\end{tabular*}
\end{table}

\begin{figure}[t]
    \centering
    \includegraphics[width=\columnwidth]{\detokenize{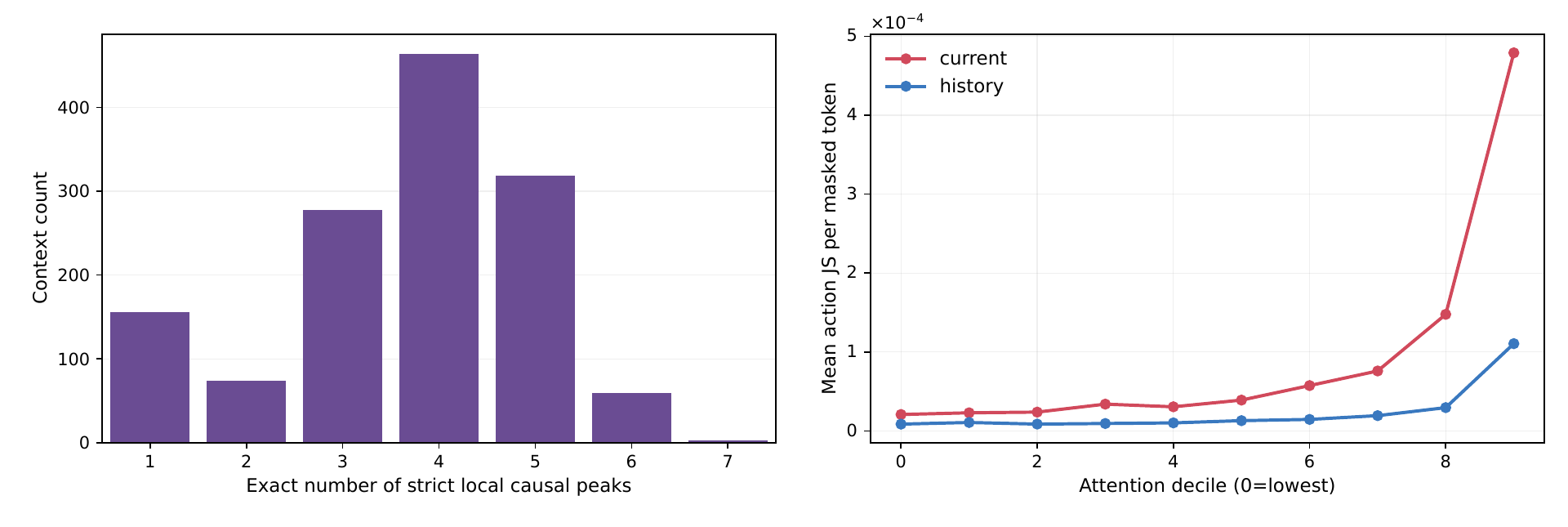}}
    \caption{Causal analysis on R2R-CE val-unseen.
    Among \(1{,}839\) evaluated episodes, \(778\) provide the required
    16-frame history.
    Left: causal-peak counts over \(1{,}353\) eligible contexts.
    Right: per-token intervention JS across attention deciles
    (layers 21, 24, and 27), using one context per eligible episode.
    Current-frame sensitivity is \(3.98\times\) that of the most
    influential selected historical anchor.}
    \label{fig:causal_motivation}
\end{figure}

\paragraph{Current-history asymmetry.}
Figure~\ref{fig:causal_motivation} (left) shows multiple historical
influence peaks in \(88.47\%\) of the measured contexts, averaging
\(3.67\) peaks per context. Peaks are strict local maxima of
leave-one-frame-out action-distribution Jensen-Shannon (JS)
divergence above the context median.
On the right, we compare the current frame with the selected
historical anchor exhibiting the largest leave-one-frame-out JS
in each context. Tokens are ranked by late-layer action-query
attention and divided into ten matched-size groups. Each group
is replaced with its source frame's mean embedding, preserving
sequence length and positions.
The mean JS per replaced token is \(9.31\times10^{-5}\) for the
current frame and \(2.34\times10^{-5}\) for the historical comparator,
with current-frame interventions producing \(3.98\times\) the
historical value.
Together, these observations motivate preserving dense current
perception while retaining complementary historical evidence
from multiple moments.

\subsection{Cross-Dataset, Task, and Model Transfer}
\label{sec:generalization}

\paragraph{RxR-CE.}
Table~\ref{tab:rxr} evaluates transfer to RxR-CE with the unchanged
\(470+196\)-token allocation. At the matched visual-token budget,
ours achieves the highest SR, SPL, and nDTW and the lowest NE among
the compared pruning methods. Relative to the best competing result
on each metric, ours improves SR, SPL, and nDTW by \(5.15\),
\(7.12\), and \(6.66\) points, respectively, and reduces NE by
\(0.64\) m, demonstrating better preservation of navigation success,
path efficiency, and trajectory fidelity under compression.

\begin{table}[t]
\centering
\small
\caption{
RxR-CE val-unseen comparison (SR/SPL/OS/nDTW in \%; NE in m).
All pruning methods share a final \(666\)-token budget.
}
\label{tab:rxr}
\begin{tabular}{lrrrrr}
\toprule
Method
& SR \(\uparrow\)
& SPL \(\uparrow\)
& OS \(\uparrow\)
& nDTW \(\uparrow\)
& NE \(\downarrow\) \\
\midrule
\rowcolor[gray]{0.90}
StreamVLN
& 54.48 & 46.89 & 63.61 & 63.67 & 5.72 \\
\midrule
SparseVLM
& 41.35 & 35.79 & 49.11 & 48.59 & 7.05 \\
DivPrune
& 40.72 & 28.36 & 68.49 & 38.50 & 7.34 \\
VisPruner
& 41.07 & 28.88 & 68.38 & 39.22 & 7.15 \\
A-MMR
& 46.74 & 34.61 & \textbf{70.37} & 46.99 & 6.62 \\
\textbf{Ours}
& \textbf{51.89} & \textbf{42.91} & 67.18
& \textbf{55.25} & \textbf{5.98} \\
\bottomrule
\end{tabular}
\end{table}

\begin{figure}[t]
    \centering
    \includegraphics[width=\columnwidth]{\detokenize{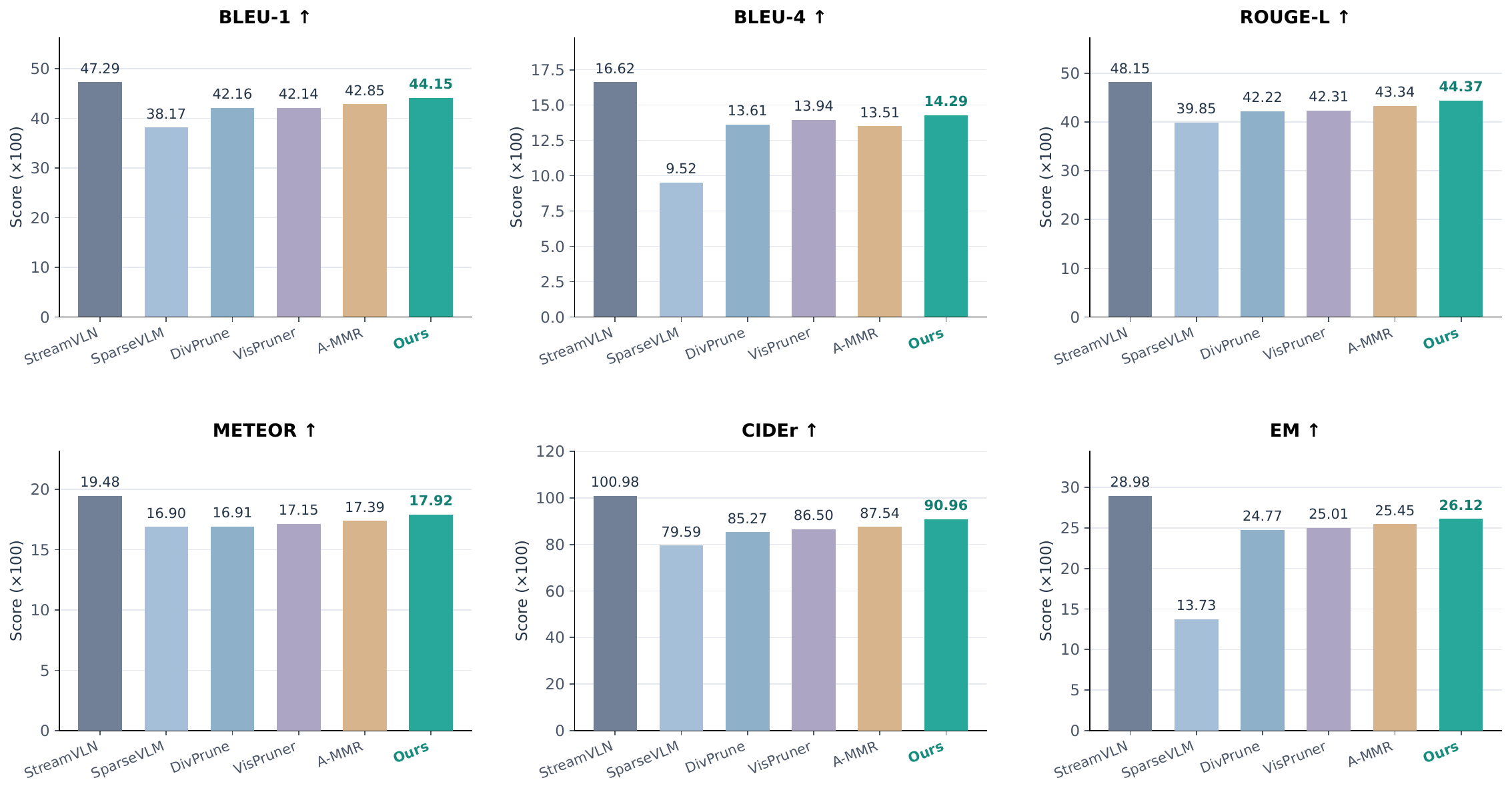}}
    \caption{ScanQA answer-quality comparison on \(4{,}675\)
    questions under the adapted 16-frame RGB protocol.
    All compressed methods retain \(666\) visual tokens;
    Uniform-16 retains \(3{,}136\).}
    \label{fig:scanqa_quality_main}
\end{figure}

\paragraph{ScanQA.}
Figure~\ref{fig:scanqa_quality_main} compares answer quality under
the adapted 16-frame RGB protocol. At the matched \(666\)-token
budget, ours outperforms all competing pruning methods across
the six answer metrics. Relative to the best competing result
on each metric, the gains are \(1.30\) BLEU-1, \(0.35\) BLEU-4,
\(1.03\) ROUGE-L, \(0.53\) METEOR, \(3.42\) CIDEr, and \(0.67\)
EM points, demonstrating stronger preservation of answer quality
when visual memory compression is applied beyond navigation.

\paragraph{NaVILA.}
Table~\ref{tab:navila_main} compares pruning methods adapted to NaVILA
at a matched \(607\)-token budget. Our plug-in retains \(411\)
historical tokens and all \(196\) current-view tokens, reducing the
visual budget by \(61.3\%\).
Our method achieves the highest SR, SPL, and nDTW and the lowest NE among compressed methods. Compared with SparseVLM, the strongest competitor
on these metrics, ours improves SR, SPL, and nDTW by \(4.84\),
\(5.27\), and \(4.76\) points, respectively, and reduces NE by
\(0.34\) m.

\begin{table}[t]
\centering
\footnotesize
\caption{
NaVILA adaptations on \(1{,}839\) R2R-CE val-unseen episodes
(SR/SPL/OS/nDTW: \%; NE: m).
Compressed methods target \(607\) retained visual tokens,
versus \(1{,}568\) for unpruned NaVILA.
Ours provides the action decoder with \(411\) historical tokens
and all \(196\) current-view tokens.
Competitors preserve their native selection rules and
architecture-adapted pruning locations.
}
\label{tab:navila_main}
\resizebox{\columnwidth}{!}{%
\begin{tabular}{lrrrrrr}
\toprule
Method & Tokens \(\downarrow\) & SR \(\uparrow\) & SPL \(\uparrow\) & OS \(\uparrow\) & NE \(\downarrow\) & nDTW \(\uparrow\) \\
\midrule
\rowcolor[gray]{0.90}
NaVILA & 1,568 & 54.16 & 49.58 & 61.66 & 5.22 & 63.81 \\
\midrule
SparseVLM & 607 & 41.71 & 34.79 & \textbf{65.25} & 6.50 & 49.09 \\ 
DivPrune & 607 & 27.51 & 20.57 & 51.82 & 7.50 & 37.57 \\
VisPruner & 607 & 19.63 & 14.19 & 42.41 & 7.80 & 35.96 \\
A-MMR & 607 & 18.33 & 12.75 & 49.97 & 8.32 & 28.63 \\
\textbf{Ours} & 607 & \textbf{46.55} & \textbf{40.06} & 62.10 & \textbf{6.16} & \textbf{53.85} \\
\bottomrule
\end{tabular}%
}
\end{table}

\section{Conclusion}
\label{sec:conclusion}

We introduced Event-Structured Visual Memory Compression, a training-free method that preserves the current observation while organizing and compressing historical visual tokens through Novelty-Guided Event Anchoring and Anchor-Bounded Spatio-Temporal Compression. By allowing tokens from anchor and intermediate frames to compete for a shared budget, reduces redundant history without action-query attention, additional encoder passes, or changes to the navigation policy.








\bibliography{example_paper}

@inproceedings{anderson2018r2r,
  title     = {Vision-and-Language Navigation: Interpreting Visually-Grounded Navigation Instructions in Real Environments},
  author    = {Anderson, Peter and Wu, Qi and Teney, Damien and Bruce, Jake and Johnson, Mark and S{\"u}nderhauf, Niko and Reid, Ian and Gould, Stephen and van den Hengel, Anton},
  booktitle = {Proceedings of the IEEE Conference on Computer Vision and Pattern Recognition},
  pages     = {3674--3683},
  year      = {2018}
}

@inproceedings{krantz2020r2rce,
  title     = {Beyond the Nav-Graph: Vision-and-Language Navigation in Continuous Environments},
  author    = {Krantz, Jacob and Wijmans, Erik and Majumdar, Arjun and Batra, Dhruv and Lee, Stefan},
  booktitle = {European Conference on Computer Vision},
  pages     = {104--120},
  year      = {2020}
}

@inproceedings{chen2021hamt,
  title     = {History Aware Multimodal Transformer for Vision-and-Language Navigation},
  author    = {Chen, Shizhe and Guhur, Pierre-Louis and Schmid, Cordelia and Laptev, Ivan},
  booktitle = {Advances in Neural Information Processing Systems},
  volume    = {34},
  pages     = {5834--5847},
  year      = {2021}
}

@inproceedings{zhou2024navgpt,
  title     = {{NavGPT}: Explicit Reasoning in Vision-and-Language Navigation with Large Language Models},
  author    = {Zhou, Gengze and Hong, Yicong and Wu, Qi},
  booktitle = {Proceedings of the AAAI Conference on Artificial Intelligence},
  volume    = {38},
  number    = {7},
  pages     = {7641--7649},
  year      = {2024}
}

@inproceedings{zhang2024navid,
  title     = {{NaVid}: Video-based {VLM} Plans the Next Step for Vision-and-Language Navigation},
  author    = {Zhang, Jiazhao and Wang, Kunyu and Xu, Rongtao and Zhou, Gengze and Hong, Yicong and Fang, Xiaomeng and Wu, Qi and Zhang, Zhizheng and Wang, He},
  booktitle = {Proceedings of Robotics: Science and Systems},
  year      = {2024},
  doi       = {10.15607/RSS.2024.XX.079}
}

@inproceedings{zhou2024navgpt2,
  title     = {{NavGPT-2}: Unleashing Navigational Reasoning Capability for Large Vision-Language Models},
  author    = {Zhou, Gengze and Hong, Yicong and Wang, Zun and Wang, Xin Eric and Wu, Qi},
  booktitle = {European Conference on Computer Vision},
  pages     = {260--278},
  year      = {2024},
  doi       = {10.1007/978-3-031-72667-5_15}
}

@inproceedings{cheng2025navila,
  title     = {{NaVILA}: Legged Robot Vision-Language-Action Model for Navigation},
  author    = {Cheng, An-Chieh and Ji, Yandong and Yang, Zhaojing and Gongye, Zaitian and Zou, Xueyan and Kautz, Jan and B{\i}y{\i}k, Erdem and Yin, Hongxu and Liu, Sifei and Wang, Xiaolong},
  booktitle = {Proceedings of Robotics: Science and Systems},
  year      = {2025},
  doi       = {10.15607/RSS.2025.XXI.018}
}

@inproceedings{wei2025streamvln,
  title     = {{StreamVLN}: Streaming Vision-and-Language Navigation via {SlowFast} Context Modeling},
  author    = {Wei, Meng and Wan, Chenyang and Yu, Xiqian and Wang, Tai and Yang, Yuqiang and Mao, Xiaohan and Zhu, Chenming and Cai, Wenzhe and Wang, Hanqing and Chen, Yilun and Liu, Xihui and Pang, Jiangmiao},
  booktitle = {IEEE International Conference on Robotics and Automation},
  year      = {2026},
  eprint    = {2507.05240},
  archivePrefix = {arXiv},
  primaryClass  = {cs.RO}
}

@inproceedings{bolya2023tome,
  title     = {Token Merging: Your {ViT} but Faster},
  author    = {Bolya, Daniel and Fu, Cheng-Yang and Dai, Xiaoliang and Zhang, Peizhao and Feichtenhofer, Christoph and Hoffman, Judy},
  booktitle = {International Conference on Learning Representations},
  year      = {2023}
}

@inproceedings{shang2024prumerge,
  title     = {{LLaVA-PruMerge}: Adaptive Token Reduction for Efficient Large Multimodal Models},
  author    = {Shang, Yuzhang and Cai, Mu and Xu, Bingxin and Lee, Yong Jae and Yan, Yan},
  booktitle = {Proceedings of the IEEE/CVF International Conference on Computer Vision},
  pages     = {22857--22867},
  year      = {2025}
}

@inproceedings{zhang2024sparsevlm,
  title     = {{SparseVLM}: Visual Token Sparsification for Efficient Vision-Language Model Inference},
  author    = {Zhang, Yuan and Fan, Chun-Kai and Ma, Junpeng and Zheng, Wenzhao and Huang, Tao and Cheng, Kuan and Gudovskiy, Denis A. and Okuno, Tomoyuki and Nakata, Yohei and Keutzer, Kurt and Zhang, Shanghang},
  booktitle = {Proceedings of the 42nd International Conference on Machine Learning},
  series    = {Proceedings of Machine Learning Research},
  volume    = {267},
  pages     = {74840--74857},
  publisher = {PMLR},
  year      = {2025}
}

@inproceedings{yang2024visionzip,
  title     = {{VisionZip}: Longer Is Better but Not Necessary in Vision Language Models},
  author    = {Yang, Senqiao and Chen, Yukang and Tian, Zhuotao and Wang, Chengyao and Li, Jingyao and Yu, Bei and Jia, Jiaya},
  booktitle = {Proceedings of the IEEE/CVF Conference on Computer Vision and Pattern Recognition},
  pages     = {19792--19802},
  year      = {2025}
}

@inproceedings{alvar2025divprune,
  title     = {{DivPrune}: Diversity-based Visual Token Pruning for Large Multimodal Models},
  author    = {Alvar, Saeed Ranjbar and Singh, Gursimran and Akbari, Mohammad and Zhang, Yong},
  booktitle = {Proceedings of the IEEE/CVF Conference on Computer Vision and Pattern Recognition},
  pages     = {9392--9401},
  year      = {2025}
}

@inproceedings{zhang2025vispruner,
  title     = {Beyond Text-Visual Attention: Exploiting Visual Cues for Effective Token Pruning in {VLMs}},
  author    = {Zhang, Qizhe and Cheng, Aosong and Lu, Ming and Zhang, Renrui and Zhuo, Zhiyong and Cao, Jiajun and Guo, Shaobo and She, Qi and Zhang, Shanghang},
  booktitle = {Proceedings of the IEEE/CVF International Conference on Computer Vision},
  pages     = {20857--20867},
  year      = {2025}
}

@inproceedings{wen2025dart,
  title     = {Stop Looking for ``Important Tokens'' in Multimodal Language Models: Duplication Matters More},
  author    = {Wen, Zichen and Gao, Yifeng and Wang, Shaobo and Zhang, Junyuan and Zhang, Qintong and Li, Weijia and He, Conghui and Zhang, Linfeng},
  booktitle = {Proceedings of the 2025 Conference on Empirical Methods in Natural Language Processing},
  pages     = {9961--9980},
  year      = {2025},
  doi       = {10.18653/v1/2025.emnlp-main.505}
}

@inproceedings{lu2026stepnav,
  title     = {{STEP-Nav}: Spatial-Temporal Efficient Visual Token Pruning for Vision-and-Language Navigation with Large Language Models},
  author    = {Lu, Yantao and Sun, Shiqi and Liu, Ning and Jiang, Bo and Zhang, Ying and Chen, Jingchao and Du, Chenglie},
  booktitle = {Proceedings of the AAAI Conference on Artificial Intelligence},
  volume    = {40},
  number    = {29},
  pages     = {24097--24105},
  year      = {2026},
  doi       = {10.1609/aaai.v40i29.39588}
}

@article{wang2026historyconditioned,
  title   = {History-Conditioned Spatio-Temporal Visual Token Pruning for Efficient Vision-Language Navigation},
  author  = {Wang, Qitong and Liang, Yijun and Li, Ming and Zhou, Tianyi and Rasmussen, Christopher},
  journal = {arXiv preprint arXiv:2603.06480},
  year    = {2026},
  eprint  = {2603.06480},
  archivePrefix = {arXiv},
  primaryClass  = {cs.RO}
}

@inproceedings{lee2026splitvlm,
  title     = {{SPLIT-VLM}: Salience-Guided Partitioning towards Local Coverage for Importance-Aware Token Dropping in Vision-Language Models},
  author    = {Lee, Seungil and Lee, Gilha and Kim, Hyun},
  booktitle = {Proceedings of the 43rd International Conference on Machine Learning},
  series    = {Proceedings of Machine Learning Research},
  volume    = {306},
  pages     = {64565--64583},
  year      = {2026},
  publisher = {PMLR}
}

@inproceedings{ju2026forestprune,
  title     = {{ForestPrune}: High-ratio Visual Token Compression for Video Multimodal Large Language Models via Spatial-Temporal Forest Modeling},
  author    = {Ju, Shaobo and Song, Baiyang and Chen, Tao and Zhang, Jiapeng and Wu, Qiong and Chang, Chao and Wang, Huaixi and Zhou, Yiyi and Ji, Rongrong},
  booktitle = {Proceedings of the IEEE/CVF Conference on Computer Vision and Pattern Recognition Findings},
  pages     = {8326--8336},
  year      = {2026}
}

@inproceedings{ku2020rxr,
  title     = {Room-Across-Room: Multilingual Vision-and-Language Navigation with Dense Spatiotemporal Grounding},
  author    = {Ku, Alexander and Anderson, Peter and Patel, Roma and Ie, Eugene and Baldridge, Jason},
  booktitle = {Proceedings of the 2020 Conference on Empirical Methods in Natural Language Processing},
  pages     = {4392--4412},
  year      = {2020},
  doi       = {10.18653/v1/2020.emnlp-main.356}
}

@inproceedings{azuma2022scanqa,
  title     = {{ScanQA}: 3D Question Answering for Spatial Scene Understanding},
  author    = {Azuma, Daichi and Miyanishi, Taiki and Kurita, Shuhei and Kawanabe, Motoaki},
  booktitle = {Proceedings of the IEEE/CVF Conference on Computer Vision and Pattern Recognition},
  pages     = {19129--19139},
  year      = {2022}
}

@inproceedings{fried2018speaker,
  title     = {Speaker-Follower Models for Vision-and-Language Navigation},
  author    = {Fried, Daniel and Hu, Ronghang and Cirik, Volkan and Rohrbach, Anna and Andreas, Jacob and Morency, Louis-Philippe and Berg-Kirkpatrick, Taylor and Saenko, Kate and Klein, Dan and Darrell, Trevor},
  booktitle = {Advances in Neural Information Processing Systems},
  volume    = {31},
  year      = {2018}
}

@inproceedings{tan2019envdrop,
  title     = {Learning to Navigate Unseen Environments: Back Translation with Environmental Dropout},
  author    = {Tan, Hao and Yu, Licheng and Bansal, Mohit},
  booktitle = {Proceedings of the 2019 Conference of the North American Chapter of the Association for Computational Linguistics: Human Language Technologies},
  pages     = {2610--2621},
  year      = {2019},
  doi       = {10.18653/v1/N19-1268}
}

@inproceedings{hao2020prevalent,
  title     = {Towards Learning a Generic Agent for Vision-and-Language Navigation via Pre-Training},
  author    = {Hao, Weituo and Li, Chunyuan and Li, Xiujun and Carin, Lawrence and Gao, Jianfeng},
  booktitle = {Proceedings of the IEEE/CVF Conference on Computer Vision and Pattern Recognition},
  pages     = {13137--13146},
  year      = {2020}
}

@inproceedings{hong2021vlnbert,
  title     = {{VLN BERT}: A Recurrent Vision-and-Language {BERT} for Navigation},
  author    = {Hong, Yicong and Wu, Qi and Qi, Yuankai and Rodriguez-Opazo, Cristian and Gould, Stephen},
  booktitle = {Proceedings of the IEEE/CVF Conference on Computer Vision and Pattern Recognition},
  pages     = {1643--1653},
  year      = {2021}
}

@inproceedings{chen2022duet,
  title     = {Think Global, Act Local: Dual-Scale Graph Transformer for Vision-and-Language Navigation},
  author    = {Chen, Shizhe and Guhur, Pierre-Louis and Tapaswi, Makarand and Schmid, Cordelia and Laptev, Ivan},
  booktitle = {Proceedings of the IEEE/CVF Conference on Computer Vision and Pattern Recognition},
  pages     = {16537--16547},
  year      = {2022}
}

@inproceedings{georgakis2022map,
  title     = {Cross-Modal Map Learning for Vision and Language Navigation},
  author    = {Georgakis, Georgios and Schmeckpeper, Karl and Wanchoo, Karan and Dan, Soham and Miltsakaki, Eleni and Roth, Dan and Daniilidis, Kostas},
  booktitle = {Proceedings of the IEEE/CVF Conference on Computer Vision and Pattern Recognition},
  pages     = {15460--15470},
  year      = {2022}
}

@inproceedings{li2023blip2,
  title     = {{BLIP}-2: Bootstrapping Language-Image Pre-training with Frozen Image Encoders and Large Language Models},
  author    = {Li, Junnan and Li, Dongxu and Savarese, Silvio and Hoi, Steven},
  booktitle = {Proceedings of the 40th International Conference on Machine Learning},
  series    = {Proceedings of Machine Learning Research},
  volume    = {202},
  pages     = {19730--19742},
  publisher = {PMLR},
  year      = {2023}
}

@inproceedings{liu2024llava,
  title     = {Improved Baselines with Visual Instruction Tuning},
  author    = {Liu, Haotian and Li, Chunyuan and Li, Yuheng and Lee, Yong Jae},
  booktitle = {Proceedings of the IEEE/CVF Conference on Computer Vision and Pattern Recognition},
  pages     = {26296--26306},
  year      = {2024}
}

@inproceedings{rao2021dynamicvit,
  title     = {{DynamicViT}: Efficient Vision Transformers with Dynamic Token Sparsification},
  author    = {Rao, Yongming and Zhao, Wenliang and Liu, Benlin and Lu, Jiwen and Zhou, Jie and Hsieh, Cho-Jui},
  booktitle = {Advances in Neural Information Processing Systems},
  volume    = {34},
  pages     = {13937--13949},
  year      = {2021}
}

@inproceedings{liang2022evit,
  title     = {Not All Patches Are What You Need: Expediting Vision Transformers via Token Reorganizations},
  author    = {Liang, Youwei and Ge, Chongjian and Tong, Zhan and Song, Yibing and Wang, Jue and Xie, Pengtao},
  booktitle = {International Conference on Learning Representations},
  year      = {2022}
}

@inproceedings{yin2022avit,
  title     = {{A-ViT}: Adaptive Tokens for Efficient Vision Transformer},
  author    = {Yin, Hongxu and Vahdat, Arash and Alvarez, Jose M. and Mallya, Arun and Kautz, Jan and Molchanov, Pavlo},
  booktitle = {Proceedings of the IEEE/CVF Conference on Computer Vision and Pattern Recognition},
  pages     = {10809--10818},
  year      = {2022}
}

@inproceedings{fayyaz2022ats,
  title     = {Adaptive Token Sampling for Efficient Vision Transformers},
  author    = {Fayyaz, Mohsen and Koohpayegani, Soroush Abbasi and Jafari, Farnoush Rezaei and Sengupta, Sunando and Joze, Hamid Reza Vaezi and Sommerlade, Eric and Pirsiavash, Hamed and Gall, Juergen},
  booktitle = {European Conference on Computer Vision},
  pages     = {396--414},
  year      = {2022}
}

@inproceedings{xu2022evovit,
  title     = {{Evo-ViT}: Slow-Fast Token Evolution for Dynamic Vision Transformer},
  author    = {Xu, Yifan and Zhang, Zhijie and Zhang, Mengdan and Sheng, Kekai and Li, Ke and Dong, Weiming and Zhang, Liqing and Xu, Changsheng and Sun, Xing},
  booktitle = {Proceedings of the AAAI Conference on Artificial Intelligence},
  volume    = {36},
  number    = {3},
  pages     = {2964--2972},
  year      = {2022},
  doi       = {10.1609/aaai.v36i3.20202}
}

@inproceedings{chen2024fastv,
  title     = {An Image Is Worth 1/2 Tokens After Layer 2: Plug-and-Play Inference Acceleration for Large Vision-Language Models},
  author    = {Chen, Liang and Zhao, Haozhe and Liu, Tianyu and Bai, Shuai and Lin, Junyang and Zhou, Chang and Chang, Baobao},
  booktitle = {European Conference on Computer Vision},
  year      = {2024},
  doi       = {10.1007/978-3-031-73004-7_2}
}

@inproceedings{kang2025adaptivevln,
  title     = {Harnessing Input-Adaptive Inference for Efficient {VLN}},
  author    = {Kang, Dongwoo and Perincherry, Akhil and Coalson, Zachary and Gabriel, Aiden and Lee, Stefan and Hong, Sanghyun},
  booktitle = {Proceedings of the IEEE/CVF International Conference on Computer Vision},
  pages     = {8219--8229},
  year      = {2025}
}
\bibliographystyle{icml2027}

\newpage
\appendix
\clearpage
\appendix

\end{document}